\documentclass[journal]{IEEEtran}

\usepackage{amsmath,amssymb}
\usepackage{graphicx}
\usepackage{xcolor}
\usepackage{iftex}
\ifPDFTeX
  \usepackage[T1]{fontenc}
  
  \usepackage[scaled=0.92]{helvet}
  \usepackage{courier}
\else
\usepackage{fontspec}
\fi
\usepackage{cite}
\usepackage{booktabs}
\usepackage{array}
\usepackage[hidelinks]{hyperref}
\usepackage{placeins}
\title{\fontsize{20}{24}\selectfont LongcheerVLA-1: Gaze-Regularized Cross-Tower\\Conditioning for Vision-Language-Action Pretraining}

\author{Guozhong~Luo, Jun~Zhang\textsuperscript{*}, Cheng~Ge\textsuperscript{*}, Bing~Shen, and Lihui~Cheng%
    \thanks{\textsuperscript{*}Jun Zhang and Cheng Ge share second authorship.}}
\hypersetup{pdfauthor={Guozhong Luo, Jun Zhang, Cheng Ge, Bing Shen, Lihui Cheng}}

\begin{document}
\maketitle

\begin{abstract}
A robot following a single instruction may need to track different spatial relations as it grasps, transports, and places an object. We present LongcheerVLA-1, a vision-language-action model that combines layerwise cross-tower conditioning with gaze supervision guided by task prompts. Each of the vision-language backbone's eight full-attention layers supplies keys and values from the observation prefix to a corresponding block in a flow-matching action expert. We train a gaze teacher on robot demonstrations with region annotations for selected frames. Given the same frame, a grasp prompt directs the teacher to the gripper tips and the object, whereas a placement prompt also brings the destination into focus. The teacher generates heatmaps offline to supervise the backbone's text-to-visual attention during training. The policy requires no gaze teacher at inference time. We pretrain on 13{,}284 hours of human and robot demonstrations and fine-tune the model separately on two simulation benchmarks. LongcheerVLA-1 achieves mean success rates of 98.30\% on LIBERO and 68.2\% on RoboCasa Panda, exceeding the published results for $\pi_{0.5}$ by 1.45 and 6.1 percentage points, respectively. The largest gain across the four LIBERO suites occurs on LIBERO-10, where our policy achieves 95.8\% success on long-horizon tasks compared with 92.4\% for $\pi_{0.5}$. Pretrained model weights are available at \textcolor{blue}{\url{https://huggingface.co/alexanta/longcheervla-1-base}}.
\end{abstract}


\section{Introduction}
\label{sec:introduction}

\IEEEPARstart{W}{hen} a robot places two items into a basket in sequence, the instruction stays the same, but the spatial relations that guide its actions change. To grasp the first item, the robot must locate the gripper tips relative to the object. As it carries the object, it must track the object's position relative to the basket opening. Once it releases the object, it must locate the next item. How can a vision-language model (VLM) encode the spatial relations that matter at each stage and convey them to a continuous control policy?

Vision-language-action (VLA) models use pretrained vision-language representations for robot control~\cite{zitkovich2023rt2,kim2025openvla}. In policies such as $\pi_0$ and $\pi_{0.5}$, an action expert uses flow matching to generate chunks of continuous actions~\cite{black2024pi0,physical2025pi05}. The visual information available to the expert depends on what the backbone learns during training and which of its representations the expert can access.

\begin{figure}[!t]
    \centering
    \includegraphics[width=\columnwidth]{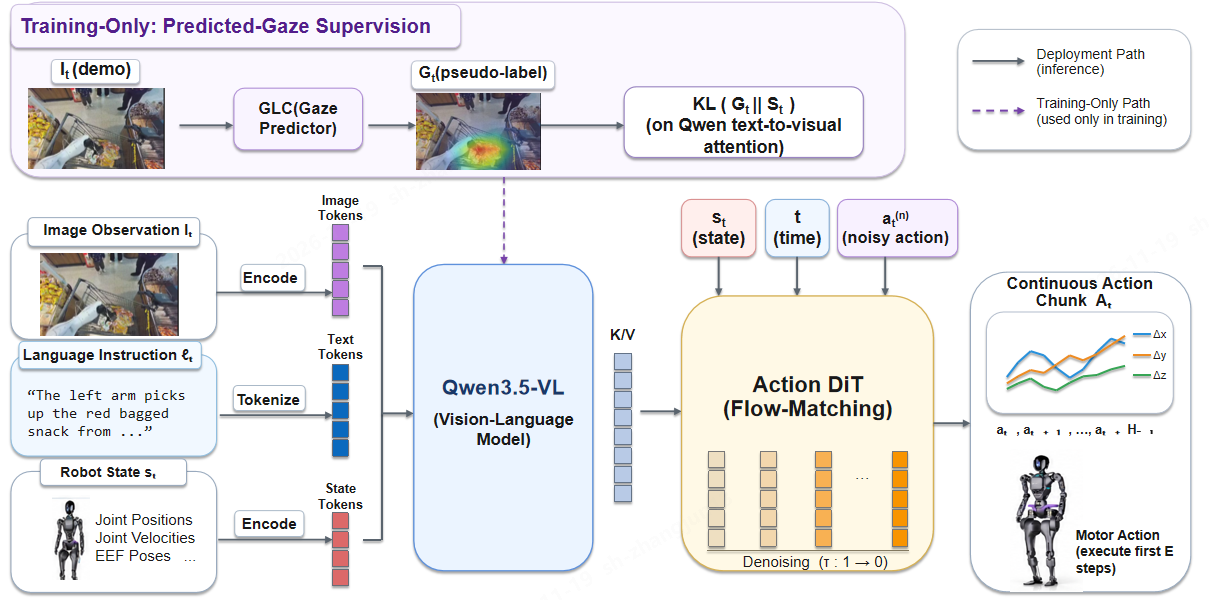}
    \caption{Overview of LongcheerVLA-1. The policy generates a continuous action chunk from images, a language instruction, and the robot state. A gaze teacher uses demonstration videos and task prompts to generate heatmaps offline. During training, a Kullback--Leibler (KL) divergence loss aligns the backbone's text-to-visual attention with these heatmaps. Only the lower branch runs at deployment.}
    \label{fig:overview}
\end{figure}

LongcheerVLA-1 (Fig.~\ref{fig:overview}) pairs a Qwen3.5-4B vision-language backbone~\cite{qwen35model} with a diffusion Transformer action expert (Action DiT) trained by flow matching. Each of the backbone's eight full-attention layers supplies the keys and values (K/V) of the observation prefix to one Action DiT block (Fig.~\ref{fig:architecture}). Each block thus receives vision-language features from a different backbone layer. The expert reuses all eight sets of K/V at every integration step for a given action chunk.

During pretraining, the backbone also learns to predict subtask descriptions and future action tokens. To keep these targets separate from the observations available at deployment, we place observation tokens in a prefix and supervision tokens in a suffix. An attention mask prevents prefix tokens from attending to the suffix. The action expert reads only the prefix K/V from the backbone. We stop flow-matching gradients at this interface so that token prediction and gaze supervision train the backbone. During post-training, we remove the suffix and allow flow-matching gradients to update both towers through the K/V interface.

To guide the backbone's attention, we adapt the global--local correlation (GLC) gaze model~\cite{lai2022glc} to accept standardized task prompts. The same frame can support several operations. A grasp prompt directs the teacher to the gripper tips and the object, while a placement prompt also highlights the destination. We use the resulting multi-region heatmaps as spatial pseudo-labels. A Kullback--Leibler (KL) divergence loss aligns the backbone's text-to-visual attention with these targets. Fig.~\ref{fig:qualitative} illustrates how the targets change as a robot places two objects in a basket.

We make three contributions.
\begin{itemize}
    \item We pair each full-attention layer in a hybrid vision-language backbone with one action expert block. Each block reuses the prefix K/V computed by its paired layer.
    \item We pretrain jointly on human and robot demonstrations using a shared 60-dimensional representation for states and actions. An attention mask prevents the prefix from attending to supervision tokens. We control gradient flow between the towers separately at each training stage.
    \item We train a gaze teacher with task prompts and multi-region annotations to guide attention to the spatial relations involved in manipulation. After post-training, our policy achieves mean success rates of 98.30\% on LIBERO and 68.2\% on RoboCasa Panda.
\end{itemize}

\FloatBarrier

\section{Related Work}
\label{sec:related}

\subsection{Vision-Language-Action Models and Continuous Control}

RT-2 and OpenVLA encode robot actions as discrete tokens, allowing VLMs to learn control policies through sequence prediction~\cite{zitkovich2023rt2,kim2025openvla}. Diffusion Policy generates continuous action sequences through conditional denoising~\cite{chi2023diffusion}. The $\pi_0$ model pairs a pretrained VLM with a flow-matching action expert. Its successor, $\pi_{0.5}$, uses co-training on heterogeneous data to improve generalization in open-world settings~\cite{black2024pi0,physical2025pi05}. We retain the flow-matching objective and study how spatial representations learned at different depths of the backbone can guide action generation.

\subsection{Layerwise Conditioning of Action Experts}

MoTVLA combines general vision-language reasoning with fast inference for action generation~\cite{huang2025motvla}. SmolVLA connects a compact VLM to a flow-matching action expert through cross-attention and self-attention~\cite{shukor2025smolvla}. LayerRoute learns action-conditioned weights for mixing representations across depths~\cite{lu2026layerroute}. We use a fixed mapping between the two towers. Each action expert block reads the K/V projections that one full-attention layer computes for the observation prefix.

\subsection{Action Supervision and Information Flow}

Discrete and continuous action representations can provide complementary supervision. FAST encodes action sequences in the frequency domain for efficient autoregressive token prediction~\cite{pertsch2025fast}. The training procedure for $\pi_{0.5}$ uses both discrete and continuous actions~\cite{physical2025pi05}. Knowledge Insulation studies how a continuous action expert interacts with a pretrained VLM and examines how gradient control and auxiliary losses shape the backbone's representations~\cite{driess2025knowledge}.

We control information flow in the forward and backward passes separately. In the forward pass, the attention mask and the choice of K/V determine which tokens the expert can access. In the backward pass, stopping gradients at the K/V interface restricts flow-matching updates to the expert during pretraining. We lift this restriction during post-training so that the continuous action objective also refines the backbone's representations.

\subsection{Egocentric Gaze and Attention Regularization}

GLC learns to predict human gaze locations from first-person video~\cite{lai2022glc}. Pani and Yang map predicted gaze heatmaps to visual tokens and use KL divergence to regularize attention within a VLA model~\cite{pani2026gaze}. We study how the intended operation should shape the heatmap itself. We pair the same video clip with several prompts, each specifying a different focus of attention. Training on weighted region annotations allows the teacher to highlight the gripper, object, and destination simultaneously and to assign them different weights. Deployment requires neither eye tracking nor gaze prediction.

\section{Method}
\label{sec:method}

\begin{figure*}[!t]
    \centering
    \includegraphics[width=\textwidth]{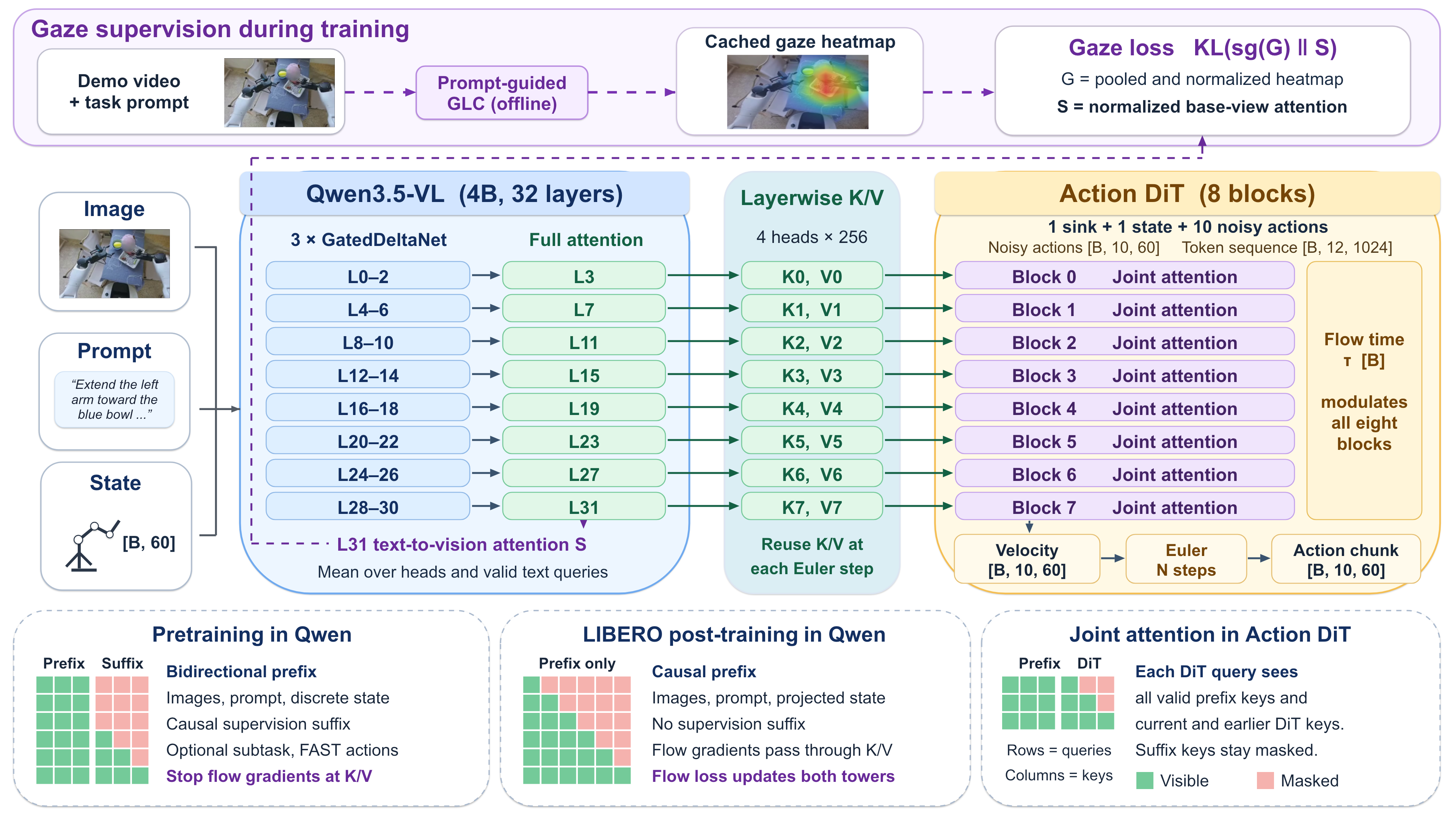}
    \caption{Layerwise cross-tower conditioning in LongcheerVLA-1. Each full-attention layer of Qwen3.5-4B supplies prefix K/V to a corresponding Action DiT block. The top row shows how offline gaze targets supervise the backbone. The dashed line marks the attention readout from the last full-attention layer. The bottom row shows attention masks for pretraining, LIBERO post-training, and the action expert. Layer indices start at zero.}
    \label{fig:architecture}
\end{figure*}

\subsection{Problem Formulation}
\label{sec:problem}

At environment step $t$, the policy receives
\begin{equation}
    o_t=(I_t,\iota_t,s_t),
    \label{eq:observation}
\end{equation}
where $I_t$ denotes the available camera observations, $\iota_t$ the task instruction, and $s_t$ the current robot state. The policy predicts an action chunk
\begin{equation}
    A_t=[a_t,a_{t+1},\ldots,a_{t+H-1}]
    \in\mathbb{R}^{H\times D},
    \label{eq:action_chunk}
\end{equation}
where $H$ is the prediction horizon and $D$ is the action dimension. The configuration in Fig.~\ref{fig:architecture} uses $H=10$ and $D=60$.

Each training example includes a demonstrated action chunk $A_t^\ast$ and may also include a subtask annotation $z_t$ or an offline gaze target $G_t$. The policy encodes the observations as a token prefix
\begin{equation}
    P_t=
    [E_I(I_t);E_T(\iota_t);E_S(s_t)],
    \label{eq:prefix}
\end{equation}
where $E_I$ and $E_T$ encode the images and the instruction, respectively. The state encoder $E_S$ varies by training stage. During pretraining, we discretize the state and encode it as text tokens. During post-training and deployment, a multilayer perceptron projects the continuous state into a single prefix token.

During pretraining, auxiliary supervision tokens form a suffix
\begin{equation}
    Y_t=
    [\operatorname{tok}(z_t);
     \operatorname{enc}(A_t^\ast)],
    \label{eq:postfix}
\end{equation}
where we omit the first term if the subtask annotation is unavailable. The encoder $\operatorname{enc}$ tokenizes continuous actions with FAST~\cite{pertsch2025fast}. During pretraining, all valid prefix tokens can attend to one another in Qwen's full-attention layers. Each suffix token can attend to the prefix, itself, and preceding suffix tokens. Prefix tokens cannot attend to the suffix. The backbone passes only valid prefix K/V to the action expert. During post-training and deployment, we retain only the prefix and apply a causal mask in token order.

\subsection{Two-Tower Architecture}
\label{sec:dual_tower}

The backbone contains 32 layers in eight groups. Each group consists of three GatedDeltaNet layers followed by one full-attention layer. Action DiT consists of eight blocks. Given the current state $s_t$, flow time $\tau\in[0,1]$, and noisy action chunk $X_\tau$, the expert constructs the input sequence
\begin{equation}
    Z_\tau^{(0)}
    =
    [e_{\mathrm{sink}};\,
      f_s(s_t);\,
      f_a(X_\tau)],
    \label{eq:dit_tokens}
\end{equation}
where $e_{\mathrm{sink}}$ is a learnable sink token, $f_s$ is the expert's own projection of the continuous state, and $f_a$ projects each noisy action separately. With one state observation and $H=10$, the sequence contains 12 tokens, comprising one sink token, one state token, and ten action tokens. A flow-time embedding modulates each block through adaptive normalization. We predict the velocity field from the outputs at the ten action-token positions.

\subsection{Layerwise Cross-Tower K/V Conditioning}
\label{sec:kv_interface}

Let
\begin{equation}
    \mathcal{F}_{\mathrm{sel}}
    =
    \{3,7,11,15,19,23,27,31\}
    \label{eq:selected_layers}
\end{equation}
denote the zero-based indices of the full-attention layers, ordered by depth as $\ell_1,\ldots,\ell_8$. For each layer $\ell_b$, we extract the keys and values at valid prefix positions to form
\begin{equation}
    \mathcal{C}_t^{(b)}
    =
    (K_t^{(b)},V_t^{(b)})
    =
    (K_{P_t}^{\ell_b},V_{P_t}^{\ell_b}),
    \qquad b=1,\ldots,8.
    \label{eq:layer_kv}
\end{equation}
We exclude padding and missing observations. The expert reuses the layer's K/V directly, so it needs no additional projection of the layer's output.

Each Action DiT block computes queries, keys, and values from its current token sequence. For block $b$, we denote these projections by $Q_D^{(b)},K_D^{(b)},V_D^{(b)}$. We concatenate the prefix keys and values from the paired backbone layer with the block's own keys and values along the token dimension,
\begin{equation}
    \bar K_D^{(b)}
    =
    [K_t^{(b)};K_D^{(b)}],
    \qquad
    \bar V_D^{(b)}
    =
    [V_t^{(b)};V_D^{(b)}].
    \label{eq:joint_kv}
\end{equation}
The block computes joint attention as
\begin{equation}
    U_D^{(b)}
    =
    \operatorname{softmax}\!\left(
       \frac{Q_D^{(b)}(\bar K_D^{(b)})^\top}
            {\sqrt{d_k}}
       +M_D^{(b)}
    \right)\bar V_D^{(b)},
    \label{eq:joint_attention}
\end{equation}
where $M_D^{(b)}$ allows each query to attend to all valid prefix positions and to its own and preceding positions in the expert's sequence. Block $b$ reads prefix projections only from its paired backbone layer. For a given observation, all eight sets of prefix K/V remain fixed throughout flow integration.

\subsection{Offline Gaze Targets and Text-to-Visual Attention}
\label{sec:gaze}

\paragraph{Adapting human gaze prediction to robotic manipulation}
We start with a GLC model pretrained on Ego4D. GLC predicts human gaze locations in first-person video by correlating global scene information with local visual features~\cite{lai2022glc}. A video can show a gripper, an object, and a basket without revealing which spatial relation matters for the next action. Grasping depends on the position of the gripper tips relative to the object. Placement also depends on the object's position relative to the basket opening, even if the basket remains stationary. We therefore train a separate gaze teacher on robot demonstrations, using a task prompt to specify the relevant spatial relations.

\paragraph{Task prompts and multi-region supervision}
We choose $p_t$ from four standardized prompts. \emph{Target Focus} directs the teacher to the object to manipulate. \emph{Grasp Focus} highlights both the gripper tips and the object. \emph{Place Focus} adds the destination during transport and placement. \emph{Operation Focus} covers the local workspace around the gripper. The prompt specifies which entities and relations to consider, and the video provides their locations.

We can assign several prompts to the same sampled frame. For each prompt, we annotate the relevant regions and their relative importance. We rasterize the bounding boxes or polygons, smooth each region with a Gaussian kernel, and weight it by its annotated importance. Taking the pixelwise maximum across regions yields a $64\times64$ soft target heatmap that can highlight both the object and a spatially separate destination.

\paragraph{Learning task-dependent spatial relations}
We sample eight $256\times256$ frames at intervals of $8/30$ seconds, ending at time $t$. GLC produces spatial features $F_t$ and initial gaze scores $Z_t$ for the current frame. We encode $p_t$ with multilingual MiniLM~\cite{minilm}. Cross-modal attention uses visual features pooled to $16\times16$ as queries and prompt token features as keys and values. The fusion module upsamples the attention output and adds it to the visual features. It then uses the global prompt embedding to scale and shift each feature channel. A convolutional head predicts a spatial residual, yielding the teacher heatmap
\begin{equation}
    H_t=\sigma\!\left(\mathcal C(Z_t)+\mathcal R_\psi(F_t,p_t)\right),
    \label{eq:gaze_teacher}
\end{equation}
where $\mathcal C$ centers the initial scores across spatial locations and applies an affine calibration, $\mathcal R_\psi$ fuses the prompt with the visual features and predicts the residual, and $\sigma$ is the sigmoid function. We initialize the final layer of the residual head to zero to preserve GLC's initial ranking of spatial locations.

To adapt the teacher to real robots, we use 186 demonstrations with 13{,}453 valid prompt annotations at 3{,}500 sampled time points. We weight annotations by reliability and exclude missing or ignored samples. The training objective combines KL divergence between the predicted and target heatmap distributions, a graded Dice loss, and a prompt-pair loss with weights of $1$, $1$, and $0.2$, respectively.

We freeze the text encoder and the GLC visual backbone. We train the prompt fusion and residual prediction modules and fine-tune the last two GLC decoder blocks and the output head. We train for 30 epochs and select the checkpoint at epoch 24 based on the mean Graded Dice score across the four prompts on the validation set.

\begin{table}[!t]
    \centering
    \caption{Validation Graded Dice scores for the gaze teacher trained on real-robot demonstrations. Higher scores indicate greater overlap. Gain is the absolute change from initialization to epoch 24.}
    \label{tab:gaze-teacher}
    \small
    \setlength{\tabcolsep}{3pt}
    \begin{tabular*}{\columnwidth}{@{\extracolsep{\fill}}lrrr@{}}
        \toprule
        Prompt & Initial & Epoch 24 & Gain \\
        \midrule
        Target Focus    & 0.2803 & \textbf{0.4170} & +0.1367 \\
        Grasp Focus     & 0.4617 & \textbf{0.6273} & +0.1656 \\
        Place Focus     & 0.4815 & \textbf{0.6270} & +0.1455 \\
        Operation Focus & 0.5864 & \textbf{0.7661} & +0.1797 \\
        \midrule
        Macro-average & 0.4525 & \textbf{0.6094} & +0.1569 \\
        \bottomrule
    \end{tabular*}
\end{table}

\paragraph{Validation of teacher heatmaps}
We measure the overlap between predicted heatmaps and graded region annotations on six validation videos from four recording groups. We evaluate all four prompts at the same 130 time points. The teacher's Graded Dice score improves for every prompt (Table~\ref{tab:gaze-teacher}). The macro-average increases from 0.4525 to 0.6094, an absolute gain of 0.1569 and a relative improvement of 34.67\%. Operation Focus yields the largest absolute gain (0.1797). These scores measure how closely the teacher's predictions match the annotations. Table~\ref{tab:gaze-ablation} evaluates how policies trained with different forms of gaze supervision perform in closed-loop control.

\paragraph{Generating spatial pseudo-labels offline}
We use two frozen variants of the gaze teacher to generate heatmaps offline. For real-robot demonstrations, we select prompts from skill labels and task descriptions. For simulated demonstrations, we select prompts from clauses in the task instruction. The simulation teacher also incorporates DINOv2 features from the current frame~\cite{dinov2} and refines the heatmap with a multiscale prediction head.

For multistage tasks in simulation, we use the sequence of gripper openings and closings over the full demonstration to help determine when to switch prompts. This segmentation is used only to generate training targets offline. Both teachers receive visual input only from the current and preceding frames.

We use the teacher's heatmap to supervise how the backbone distributes attention across visual tokens in the primary camera view. We apply the same geometric transformations to the heatmap and the image. Following the spatial order of the visual token merger, we sum the heatmap values in each $2\times2$ neighborhood and normalize the result to obtain $G_t$. On LIBERO, merging the $14\times14$ patch grid of a $224\times224$ image yields 49 positions. On RoboCasa, the $16\times16$ grid of a $256\times256$ image yields 64 positions. We exclude missing or invalid targets and targets from other camera views.

\paragraph{Supervising attention within the VLA model}
We read text-to-visual attention from the last full-attention layer ($\ell_g=31$, counting from zero). During pretraining, we use all valid text tokens in the prefix as queries, including those that encode the discretized state. During post-training, we use only valid instruction tokens and exclude the projected continuous state. Let $Q_t^{\mathrm{text}}$ denote the selected queries and $K_t$ the keys at all positions. The masked attention probabilities are
\begin{equation}
    \Omega_{hqi}^{\ell_g}
    =
    \operatorname{softmax}_{i}
    \left(
      \frac{
        Q_{t,hq}^{\mathrm{text}}
        (K_{t,hi})^\top
      }{\sqrt{d_k}}
      +M_{hqi}
    \right),
    \label{eq:text_visual_attention}
\end{equation}
where $h$, $q$, and $i$ index the attention head, text query, and key position, respectively. For each query, we compute the softmax over all visible keys. We then select the visual positions $\mathcal{V}_t$ of the primary view and average over the $h_q$ query heads and all valid text queries to obtain
\begin{equation}
    \widetilde S_{t,i}
    =
    \frac{1}{h_q|\mathcal{Q}_t|}
    \sum_{h=1}^{h_q}
    \sum_{q\in\mathcal{Q}_t}
    \Omega_{hqi}^{\ell_g},
    \qquad i\in\mathcal{V}_t,
    \label{eq:attention_readout}
\end{equation}
where $\mathcal{Q}_t$ excludes padding and supervision suffix tokens. The total attention mass assigned to the primary view is
\begin{equation}
    \mu_t=\sum_{i\in\mathcal{V}_t}\widetilde S_{t,i}
\end{equation}
and, for valid $\mu_t$, we normalize the spatial distribution within the view as
\begin{equation}
    S_{t,i}
    =
    \frac{\widetilde S_{t,i}}{\mu_t},
    \qquad i\in\mathcal{V}_t,
    \label{eq:normalized_attention}
\end{equation}
where $S_t$ describes how the backbone distributes attention within the primary view and $\mu_t$ measures the total attention assigned to the view before normalization.

We align the normalized attention distribution with the teacher's heatmap using the KL divergence loss $\mathcal{L}_{\mathrm{KL}}$,
\begin{equation}
    \mathcal{L}_{\mathrm{KL}}
    =
    \frac{1}{|\mathcal{B}_g|}
    \sum_{n\in\mathcal{B}_g}
    D_{\mathrm{KL}}\!\left(
       \operatorname{sg}(G_n)
       \,\middle\|\,
       S_n
    \right),
    \label{eq:gaze_kl}
\end{equation}
The term $\mathcal L_g$ in Fig.~\ref{fig:architecture} denotes $\mathcal L_{\mathrm{KL}}$. The set $\mathcal B_g$ contains samples with a valid target, camera view, and attention readout. The operator $\operatorname{sg}$ stops gradients through the target. If the set is empty, we set the loss to zero. The KL loss updates the backbone parameters that shape the representations passed to the expert. It neither rescales K/V directly nor supervises attention inside the expert.

\begin{figure*}[!t]
    \centering
    \includegraphics[width=\textwidth]{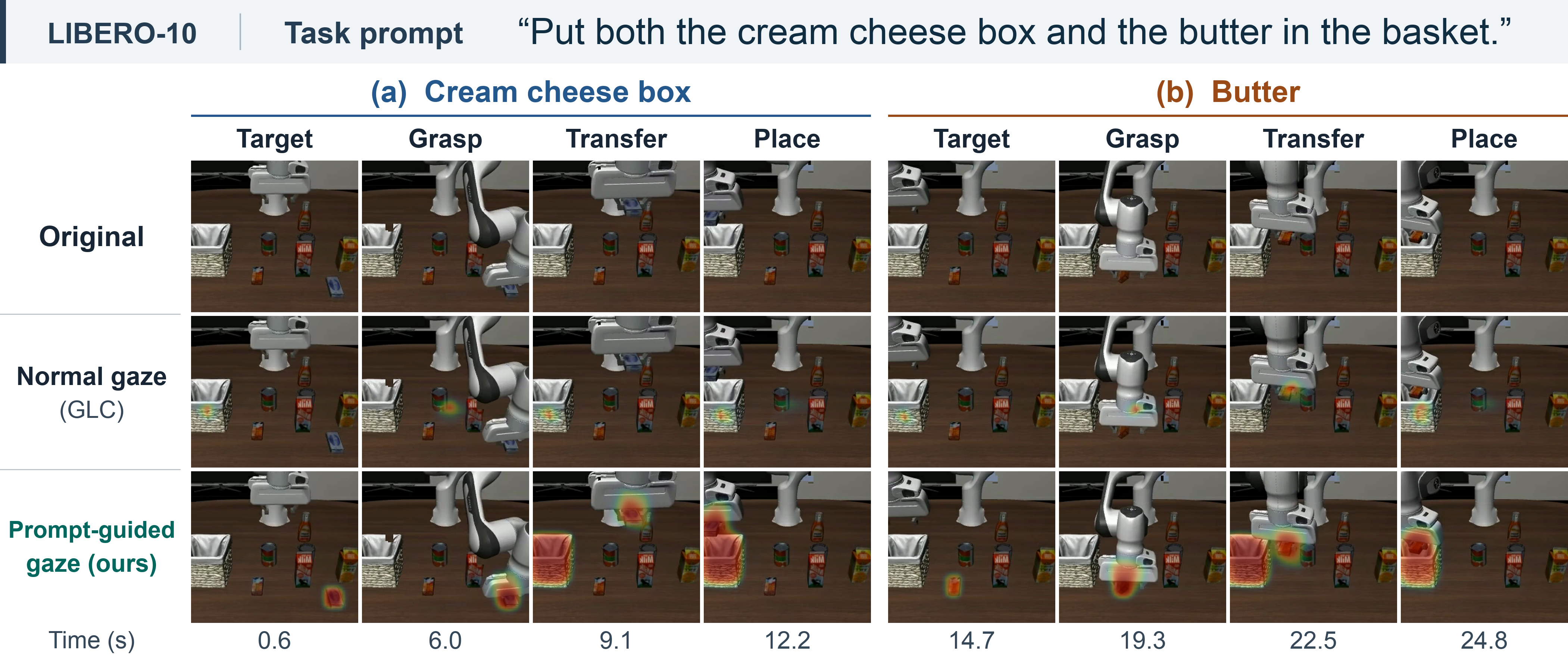}
    \caption{Offline gaze predictions for a LIBERO-10 task in which the robot places (a) a cream cheese box and (b) butter in the same basket. Each group shows target localization, grasping, transport, and placement from left to right. Timestamps appear below the frames. Each column shows the original observation, the standard GLC heatmap, and the prompt-guided heatmap at the same instant. The overlays preserve the video colors and show teacher predictions. They do not depict attention within the policy.}
    \label{fig:qualitative}
\end{figure*}

Fig.~\ref{fig:qualitative} compares the heatmaps that standard and prompt-guided GLC predict for the same LIBERO-10 demonstration. During the grasp (6.0~s), the standard GLC heatmap peaks near a can at the center of the table, while the prompt-guided heatmap highlights the cream cheese box at the lower right. During transport (9.1~s), the prompt-guided heatmap covers both the box and the basket opening. After placement (14.7~s), its peak shifts to the butter while the gripper is still above the basket. During the second transfer (22.5~s), the heatmap highlights the butter and the same basket opening.

\subsection{Training Objectives and Inference}
\label{sec:objective}

\subsubsection{Pretraining data and representations}
Our pretraining corpus spans 11 sources and contains approximately 7.5 million clips. We estimate the total duration at 13{,}284 hours by dividing each dataset's frame count by its recorded frame rate and summing the durations. Ten real-robot datasets contribute 3{,}284 hours across approximately 1.26 million episodes. Open-HumanWAM contributes 10{,}000 hours of first-person video. We draw 85\% of training samples from the robot datasets and 15\% from Open-HumanWAM. We count clips after segmenting demonstrations and set sampling weights independently of clip counts.

The robot demonstrations span six platforms (A2D, GR2, QingLong, AgiBot G1, AgiBot G2, and G2A) and include manipulation with grippers and dexterous hands in household, retail, logistics, and collaborative settings. We map robot joint and end-effector signals and the poses of both human hands into a shared 60-dimensional representation. Only action dimensions valid for the given embodiment contribute to the flow-matching loss. We apply auxiliary supervision whenever the corresponding targets are available. During pretraining, an average of 37.74\% of the samples in each logged batch had valid gaze targets.

\subsubsection{Flow-matching loss for actions}

Given a demonstrated action chunk $A_t^\ast$, we sample $\epsilon\sim\mathcal{N}(0,I)$ and $\tau\sim p(\tau)$. The linear interpolation and its target velocity are
\begin{equation}
    X_\tau
    =
    (1-\tau)A_t^\ast+\tau\epsilon,
    \qquad
    u_\tau=\epsilon-A_t^\ast,
    \label{eq:flow_path}
\end{equation}
where $\tau=1$ corresponds to Gaussian noise and $\tau=0$ to the demonstrated actions. Action DiT predicts the velocity field $v_\theta(X_\tau,\tau;s_t,\{\mathcal{C}_t^{(b)}\}_{b=1}^8)$. Let $m_{n,d}$ indicate whether action dimension $d$ is valid for sample $n$. During pretraining, we average the squared velocity error over all valid coordinates in the batch,
\begin{equation}
    \mathcal{L}_{\mathrm{flow}}
    =
    \frac{
      \displaystyle\sum_{n,k,d}
      m_{n,d}
      \left(
        v_{n,k,d}-u_{n,k,d}
      \right)^2
    }{
      \displaystyle
      \max\!\left(
        1,\,
        H\sum_{n,d}m_{n,d}
      \right)
    }.
    \label{eq:flow_loss}
\end{equation}
During post-training, we average the error over the valid coordinates of each sample before averaging across samples. The two procedures are equivalent when every sample in the batch has the same number of valid action dimensions.

\subsubsection{Auxiliary token prediction}
During pretraining, Qwen predicts the suffix autoregressively. We compute next-token cross-entropy separately for valid subtask text tokens and FAST action tokens, yielding $\mathcal L_{\mathrm{NTP}}$ and $\mathcal L_{\mathrm{act}}$, respectively. Both losses update the backbone. Action DiT predicts the continuous actions.

\subsubsection{Training objectives and gradient flow by stage}

\paragraph{Pretraining}
We minimize the weighted sum of four losses,
\begin{equation}
    \boxed{
    \mathcal{L}_{\mathrm{pre}}
    =
    \lambda_{\mathrm{flow}}\mathcal{L}_{\mathrm{flow}}
    +
    \lambda_{\mathrm{NTP}}\mathcal{L}_{\mathrm{NTP}}
    +
    \lambda_{\mathrm{act}}\mathcal{L}_{\mathrm{act}}
    +
    \lambda_{\mathrm{KL}}\mathcal{L}_{\mathrm{KL}}
    }.
    \label{eq:pretraining_loss}
\end{equation}
We set the weights for flow matching, subtask prediction, action token prediction, and gaze supervision to $1$, $0.05$, $0.30$, and $0.001$, respectively. The expert reads prefix K/V from the backbone during the forward pass. We stop flow-matching gradients at this interface during backpropagation. Thus, $\mathcal L_{\mathrm{flow}}$ updates only the action expert, while the other three losses update the backbone. The gaze teacher remains frozen.

\paragraph{Post-training}
For each benchmark, we initialize the policy from the pretraining checkpoint at step 157{,}500 and adapt its state and action representations. We remove the supervision suffix and the two token prediction losses. The post-training objective combines flow matching and gaze supervision,
\begin{equation}
    \boxed{
    \mathcal{L}_{\mathrm{post}}
    =
    \lambda_{\mathrm{flow}}\mathcal{L}_{\mathrm{flow}}
    +
    \lambda_{\mathrm{KL}}\mathcal{L}_{\mathrm{KL}}
    }.
    \label{eq:posttraining_loss}
\end{equation}
We set $\lambda_{\mathrm{flow}}=1$ and $\lambda_{\mathrm{KL}}=0.001$. Flow-matching gradients now propagate through the K/V interface and update both the backbone and the action expert. The gaze loss updates the backbone through the attention readout at layer L31.

\subsubsection{Closed-loop inference}
At deployment, the policy receives only $(I_t,\iota_t,s_t)$. A single forward pass through Qwen produces eight sets of prefix K/V. Starting from Gaussian noise, the action expert reuses these projections at each Euler step as it integrates the velocity field from $\tau=1$ to $\tau=0$. The controller executes the ten predicted actions before observing the scene again and replanning. Inference requires no gaze teacher, heatmaps, or supervision suffix.

\section{Experiments}
\label{sec:experiments}

\subsection{Simulation Benchmarks and Results}

We fine-tune LongcheerVLA-1 separately on LIBERO and RoboCasa Panda and evaluate closed-loop performance using each simulator's success criteria. For both benchmarks, we use one frame per camera view and train each policy for 100{,}000 steps with a batch size of 256. We evaluate checkpoints periodically. For each benchmark, we report the highest mean success rate among checkpoints evaluated on every task for the full set of trials.

We use $\pi_{0.5}$~\cite{physical2025pi05} as our primary baseline. Both models pair a vision-language backbone with a continuous action expert and learn from heterogeneous demonstrations. We compare our results with published scores obtained under each model's own training and evaluation protocol. Table~\ref{tab:gaze-ablation} compares variants of LongcheerVLA-1 trained with different forms of gaze supervision.

\subsubsection{LIBERO}
The Spatial, Object, and Goal suites in LIBERO test variations in spatial layout, object identity, and task goals, respectively. LIBERO-10 evaluates long-horizon manipulation~\cite{liu2023libero}. We run 50 trials for each of 10 tasks per suite, for a total of 2{,}000 trials. The policy uses two $224\times224$ camera views and 10 flow integration steps. We average the four suite success rates with equal weights.

OpenPI reports a mean success rate of 96.85\% for $\pi_{0.5}$ after 30{,}000 fine-tuning steps~\cite{openpiLibero}. LongcheerVLA-1 achieves 98.00\% after 30{,}000 post-training steps and \textbf{98.30\%} after 60{,}000 steps, exceeding the published baseline by 1.15 and \textbf{1.45} percentage points, respectively.

Our policy exceeds the reported success rate for $\pi_{0.5}$ on all four suites (Table~\ref{tab:libero-results}). The largest gain is 3.4 percentage points on LIBERO-10, where our policy achieves 95.8\% success compared with 92.4\% for $\pi_{0.5}$. This corresponds to a \textbf{44.7\%} lower failure rate.

\begin{table}[!t]
    \centering
    \caption{LIBERO success rates (\%). Baseline averages (AVG) are as reported in the cited sources. Dashes indicate unreported scores. The last row gives gains over $\pi_{0.5}$ in percentage points.}
    \label{tab:libero-results}
    \footnotesize
    \setlength{\tabcolsep}{1.5pt}
    \begin{tabular*}{\columnwidth}{@{\extracolsep{\fill}}lrrrrr@{}}
        \toprule
        Method & Spatial & Object & Goal & LIBERO-10 & AVG \\
        \midrule
        Diffusion Policy~\cite{kim2025oft} & 78.3 & 92.5 & 68.3 & 50.5 & 72.40 \\
        OpenVLA~\cite{kim2025oft} & 84.7 & 88.4 & 79.2 & 53.7 & 76.50 \\
        $\pi_0$~\cite{kim2025oft} & 96.8 & 98.8 & 95.8 & 85.2 & 94.20 \\
        OpenVLA-OFT~\cite{kim2025oft} & 97.6 & 98.4 & 97.9 & 94.5 & 97.10 \\
        Qwen-VLA-Instruct~\cite{qwenVLA2026} & -- & -- & -- & -- & 97.90 \\
        \midrule
        $\pi_{0.5}$~\cite{openpiLibero} & 98.8 & 98.2 & 98.0 & 92.4 & 96.85 \\
        LongcheerVLA-1 & \textbf{99.4} & \textbf{99.8} & \textbf{98.2} & \textbf{95.8} & \textbf{98.30} \\
        Gain over $\pi_{0.5}$ & +0.6 & +1.6 & +0.2 & +3.4 & +1.45 \\
        \bottomrule
    \end{tabular*}
\end{table}
\FloatBarrier

\subsubsection{RoboCasa (Panda)}
We follow the 24-task protocol for the single-arm Panda robot in RoboCasa v0.2~\cite{nasiriany2024robocasa,xiaomi2026}. We run 100 trials per task across five kitchen scenes, including unseen object instances and two kitchen styles held out during training. The policy uses three $256\times256$ camera views and five flow integration steps. We report the unweighted mean success rate across the 24 tasks.

LongcheerVLA-1 achieves a mean success rate of \textbf{68.2\%} on RoboCasa Panda (Table~\ref{tab:robocasa-results}). This is \textbf{6.1} percentage points above the 62.1\% reported for $\pi_{0.5}$ by the Xiaomi-Robotics-1 team under a similar evaluation protocol~\cite{xiaomi2026}.

\begin{table}[!t]
    \centering
    \caption{Mean success rates (\%) on RoboCasa Panda. Baseline results are from Table~2 of~\cite{xiaomi2026}.}
    \label{tab:robocasa-results}
    \small
    \begin{tabular}{lr}
        \toprule
        Method & Success (\%) \\
        \midrule
        UVA~\cite{li2025uva} & 50.0 \\
        UWM~\cite{zhu2025uwm} & 60.8 \\
        $\pi_0$-FAST~\cite{pertsch2025fast} & 63.6 \\
        GR00T N1.6~\cite{gr00t2025n16} & 66.2 \\
        Xiaomi-Robotics-1~\cite{xiaomi2026} & \textbf{74.5} \\
        \midrule
        $\pi_{0.5}$~\cite{physical2025pi05,xiaomi2026} & 62.1 \\
        LongcheerVLA-1 & 68.2 \\
        Gain over $\pi_{0.5}$ (percentage points) & +6.1 \\
        \bottomrule
    \end{tabular}
\end{table}
\FloatBarrier

\subsection{Ablation of Gaze Supervision on LIBERO}

\begin{table}[!t]
    \centering
    \caption{LIBERO success rates (\%) for LongcheerVLA-1. GLC variants denote the source of gaze supervision during training. AVG is the unweighted mean across the four suites.}
    \label{tab:gaze-ablation}
    \small
    \setlength{\tabcolsep}{2pt}
    \resizebox{\columnwidth}{!}{%
    \begin{tabular}{lcrrrrr}
        \toprule
        Training setup & Pretrained & Spatial & Object & Goal & LIBERO-10 & AVG \\
        \midrule
        From scratch & $\times$ & 98.0 & 99.0 & 98.0 & 94.4 & 97.35 \\
        \midrule
        No gaze supervision & $\checkmark$ & 98.0 & 99.2 & 98.0 & 94.6 & 97.45 \\
        Standard GLC & $\checkmark$ & 98.6 & 99.2 & \textbf{98.4} & 95.2 & 97.85 \\
        Prompt-guided GLC & $\checkmark$ & \textbf{99.4} & \textbf{99.8} & 98.2 & \textbf{95.8} & \textbf{98.30} \\
        \bottomrule
    \end{tabular}}
\end{table}

\paragraph{Overall performance}
With prompt-guided gaze supervision, LongcheerVLA-1 achieves \textbf{98.30\%} mean success on LIBERO (Table~\ref{tab:gaze-ablation}). Compared with the pretrained policy supervised by standard GLC (97.85\%), this represents a gain of \textbf{0.45} percentage points and a \textbf{20.9\%} relative reduction in failure rate (from 2.15\% to 1.70\%). Compared with the pretrained policy without gaze supervision (97.45\%), the gain is \textbf{0.85} percentage points and the relative reduction in failure rate is \textbf{33.3\%} (from 2.55\% to 1.70\%).

Standard GLC supervision improves mean success by 0.40 percentage points over training without gaze supervision. The policy trained with prompt-guided supervision outperforms the policy without gaze supervision on all four suites and ranks first on Spatial, Object, and LIBERO-10. Compared with the policy trained with standard GLC, it scores 0.6 percentage points higher on Object and 0.2 percentage points lower on Goal.

\paragraph{Changes in spatial layout}
The largest gains over both pretrained baselines occur on LIBERO-Spatial. With prompt-guided supervision, the policy achieves 99.4\% success, up 0.8 percentage points over standard GLC supervision and 1.4 percentage points over training without gaze supervision. The corresponding relative reductions in failure rate are 57.1\% and 70.0\%.

Across layouts, the same object can appear at different image locations. The \emph{Grasp Focus} prompt directs the teacher to highlight both the object and the gripper tips. This supervision may help the policy estimate their relative positions across layouts.

\paragraph{Long-horizon manipulation}
On LIBERO-10, the policy trained with prompt-guided GLC achieves 95.8\% success. Compared with the policy trained with standard GLC, its success rate is 0.6 percentage points higher and its failure rate is 12.5\% lower. Compared with the policy trained without gaze supervision, its success rate is 1.2 percentage points higher and its failure rate is 22.2\% lower.

Long-horizon tasks require the policy to switch targets as it completes successive subtasks. After the first placement in Fig.~\ref{fig:qualitative}, the standard GLC heatmap still peaks on the basket wall, whereas the prompt-guided heatmap peaks on the next object. This shift in the supervision target may help the policy transition from placing one item to grasping the next.

\section{Conclusion}
LongcheerVLA-1 combines a layerwise K/V interface with gaze supervision guided by task prompts. The interface gives each action expert block access to a different layer of the vision-language backbone. The gaze teacher encodes spatial relations among the gripper, object, and destination in offline heatmaps, so the deployed policy needs only images, the instruction, and the current robot state.

After benchmark-specific post-training, LongcheerVLA-1 achieves mean success rates of 98.30\% on LIBERO and 68.2\% on RoboCasa Panda. Across the four LIBERO suites, the largest gain over the published results for $\pi_{0.5}$ occurs on long-horizon tasks. In the gaze ablation, the largest gains over both pretrained baselines occur on tasks that vary the spatial layout. Future work will evaluate object localization, grasp stability, and placement accuracy separately in complex pick-and-place tasks and test whether spatial supervision also improves manipulation on physical robots.

\FloatBarrier
\IEEEtriggeratref{20}

\end{document}